\pdfoutput=1
\documentclass[runningheads]{llncs}
\usepackage[T1]{fontenc}
\usepackage{lmodern}
\usepackage{microtype}
\usepackage[utf8]{inputenc}
\let\llncsvec\vec
\let\vec\undefined
\DeclareMathAccent{\vec}{\mathord}{letters}{"7E}
\usepackage{amsmath,amssymb}
\let\vec\llncsvec
\usepackage{graphicx,booktabs,array,tabularx,placeins}
\usepackage[table]{xcolor}
\definecolor{palblue}{HTML}{E4E9F2}
\definecolor{palbluepale}{HTML}{F2F4F9}
\definecolor{palpurple}{HTML}{EFEBE2}
\definecolor{palpurplepale}{HTML}{F6F4EF}
\definecolor{palgreen}{HTML}{FBE6E0}
\definecolor{palpeach}{HTML}{FAF0DA}
\definecolor{palpeachpale}{HTML}{FDF8EC}
\graphicspath{{figs/}}
\newcommand{\nFactDevDongles}{401}  %
\newcommand{\nFactNativeRoutesDev}{243}  %
\newcommand{\nFactRecordedHoursDev}{269.5}  %
\newcommand{\nFactLegacyCoverClips}{5,221}  %
\newcommand{\nFactRMainEval}{2,628,763}  %
\newcommand{\nFactAnchorDonglesEval}{344}  %
\newcommand{\nSeeds}{3}  %
\newcommand{\nFactPilotDongles}{24}  %
\newcommand{\nGridS}{0.2}  %
\newcommand{\nHistS}{4}  %
\newcommand{\nSteps}{25}  %
\newcommand{\nHorizonMainS}{3}  %
\newcommand{\nBootstrapB}{2,000}  %
\newcommand{\nCIlevel}{95}  %
\newcommand{\nDeltaEqSkill}{0.02}  %
\newcommand{\nFolds}{5}  %
\newcommand{\nFOneNAnchors}{319,878}  %
\newcommand{\nFOneNDrivers}{62}  %
\newcommand{\nHumFreshEvalAnchors}{37,810}  %
\newcommand{\nHumFreshEvalDrivers}{58}  %
\newcommand{\nHumMinSpeedMps}{3}  %
\newcommand{\nHumGapS}{30}  %
\newcommand{\nHZOneNAnchors}{53,353}  %
\newcommand{\nHZOneNDrivers}{136}  %
\newcommand{\nHistSteps}{20}  %
\newcommand{\nRawFields}{15}  %
\newcommand{\nDerivedChannels}{5}  %
\newcommand{\nMtypeClasses}{5}  %
\newcommand{\nCtrlWindowS}{2}  %
\newcommand{\nFactRMainQlogPct}{54.9}  %
\newcommand{\nEpsExtraS}{0.05}  %
\newcommand{\nCoreGapS}{1.0}  %
\newcommand{\nPOneNDrivers}{313}  %
\newcommand{\nPOneNAnchors}{2,149,128}  %
\newcommand{\nPOneNObs}{185,104,466}  %
\newcommand{\nLegacySharePct}{5.2}  %
\newcommand{\nNoLegalPct}{17.9}  %
\newcommand{\nFullThreeSPct}{71.5}  %
\newcommand{\kpLaneProbMin}{0.5}  %
\newcommand{\kpStepS}{0.2}  %
\newcommand{\kpRolloutS}{5}  %
\newcommand{\kpRolloutNodes}{26}  %
\newcommand{\kpJerkMax}{5}  %
\newcommand{\kpTauLeadMin}{1}  %
\newcommand{\kpTauLeadMax}{3}  %
\newcommand{\kpCollisionDistM}{0.5}  %
\newcommand{\kpStateDim}{11}  %
\newcommand{\kpWidth}{64}  %
\newcommand{\kpMsgDim}{16}  %
\newcommand{\kpChannelsPerField}{8}  %
\newcommand{\kpCtxClasses}{7}  %
\newcommand{\kpValidityWeight}{0.5}  %
\newcommand{\kpQualityCols}{15}  %
\newcommand{\kpCellInputDim}{106}  %
\newcommand{\kpCellGruInputDim}{138}  %
\newcommand{\kpEpochsMax}{150}  %
\newcommand{\kpPatience}{30}  %
\newcommand{\kpEpochAnchors}{78,404}  %
\newcommand{\kpBatch}{2048}  %
\newcommand{\kpLrKin}{\ensuremath{3\times10^{-4}}}  %
\newcommand{\kpWeightDecay}{\ensuremath{10^{-4}}}  %
\newcommand{\kpLrFree}{\ensuremath{3\times10^{-3}}}  %
\newcommand{\kpHuberDelta}{1.0}  %
\newcommand{\kpGradClip}{1.0}  %
\newcommand{\kpForcingPenalty}{0.1}  %
\newcommand{\kpParamsKin}{270,247}  %
\newcommand{\kpParamsDirect}{268,562}  %
\newcommand{\kpDirectWidth}{93}  %
\newcommand{\kpParamsIdmResid}{271,148}  %
\newcommand{\kpGhrDelayMaxS}{0.4}  %
\newcommand{\kpTauA}{0.3}  %
\newcommand{\kpGhrFitAnchors}{5,000}  %
\newcommand{\kpParamsKinOpen}{270,247}  %
\newcommand{\kpParamsFree}{270,377}  %
\newcommand{\kpGrafitiWidth}{116}  %
\newcommand{\kpGrafitiHeads}{4}  %
\newcommand{\kpGrafitiParams}{275,272}  %
\newcommand{\kpUshcnOurs}{0.322}  %
\newcommand{\kpFlopsKinM}{10.72}  %
\newcommand{\kpFlopsDirectM}{8.94}  %
\newcommand{\kpFOneDiff}{+0.107}  %
\newcommand{\kpDevKinSkillThree}{0.260}  %
\newcommand{\kpDevDirSkillThree}{0.162}  %
\newcommand{\kpDevKinSkillOne}{0.228}  %
\newcommand{\kpDevDirSkillOne}{\ensuremath{-}0.088}  %
\newcommand{\kpDevKinSkillFive}{0.250}  %
\newcommand{\kpDevDirSkillFive}{0.196}  %
\newcommand{\kpDevKinMaeVEgo}{0.111}  %
\newcommand{\kpDevKinMaeAEgo}{0.119}  %
\newcommand{\kpDevKinMaeDRel}{1.274}  %
\newcommand{\kpDevKinMaeVRel}{0.439}  %
\newcommand{\kpDevDirMaeVEgo}{0.185}  %
\newcommand{\kpDevDirMaeAEgo}{0.118}  %
\newcommand{\kpDevDirMaeDRel}{1.421}  %
\newcommand{\kpDevDirMaeVRel}{0.426}  %
\newcommand{\kpDevLeadKinSkillThree}{0.178}  %
\newcommand{\kpFreshKinSkillThree}{0.294}  %
\newcommand{\kpFreshLeadKinSkillThree}{0.232}  %
\newcommand{\kpQuarterKinSkillThree}{0.249}  %
\newcommand{\kpQuarterDirSkillThree}{0.037}  %
\newcommand{\kpDegHoldKinSkillThree}{0.104}  %
\newcommand{\kpDegHoldKinSkillThreeLo}{0.082}  %
\newcommand{\kpDegHoldKinSkillThreeHi}{0.124}  %
\newcommand{\kpDegHoldDirSkillThree}{\ensuremath{-}0.233}  %
\newcommand{\kpHZThreeLevel}{0.249}  %
\newcommand{\kpHumLeadKinSkillThree}{0.214}  %
\newcommand{\kpPTwoDiffFour}{+0.0118}  %
\newcommand{\kpPTwoLoFour}{0.0003}  %
\newcommand{\kpPTwoHiFour}{0.0249}  %
\newcommand{\kpPThreeFlippedDiff}{+0.016}  %
\newcommand{\kpPOneDriversPos}{279}  %
\newcommand{\kpPOneDriversValid}{292}  %
\newcommand{\kpFOneDriversPos}{58}  %
\newcommand{\kpFOneDriversValid}{60}  %
\newcommand{\kpABOneDiff}{+0.063}  %
\newcommand{\kpABTwoDiff}{+0.056}  %
\newcommand{\kpABThreeDiff}{\ensuremath{-}0.032}  %
\newcommand{\kpABFourDiff}{\ensuremath{-}0.039}  %
\newcommand{\kpABFiveDiff}{+0.073}  %
\newcommand{\kpDevKinOpenSkillThree}{0.204}  %
\newcommand{\kpDevFreeRnnSkillThree}{0.197}  %
\newcommand{\kpDevFreeOpenSkillThree}{0.236}  %
\newcommand{\kpDevGrafitiSkillThree}{0.014}  %
\newcommand{\kpDevKinOpenSkillOne}{0.186}  %
\newcommand{\kpDevFreeOpenSkillOne}{0.166}  %
\newcommand{\kpFlopsKinOpenM}{10.72}  %
\newcommand{\kpFlopsFreeRnnM}{10.73}  %
\newcommand{\kpFlopsFreeOpenM}{10.73}  %
\newcommand{\kpFlopsGrafitiM}{406.23}  %
\newcommand{\kpHumRetrainKinSkillThree}{0.255}  %
\newcommand{\kpHumRetrainLeadKinSkillThree}{0.219}  %
\newcommand{\kpFEightDiff}{+0.083}  %
\newcommand{\kpFreshHumKinSkillThree}{0.258}  %
\newcommand{\kpFreshHumLeadKinSkillThree}{0.262}  %
\newcommand{\kpFreshHumRetrainKinSkillThree}{0.263}  %
\newcommand{\kpFreshHumRetrainLeadKinSkillThree}{0.265}  %

\newcommand{\kpInteraction}{+0.0946} %
\renewcommand{\kpABFiveDiff}{+7.3}

\renewcommand{\kpABFourDiff}{\ensuremath{-}3.9}

\renewcommand{\kpABOneDiff}{+6.3}

\renewcommand{\kpABThreeDiff}{\ensuremath{-}3.2}

\renewcommand{\kpABTwoDiff}{+5.6}

\renewcommand{\kpDegHoldDirSkillThree}{\ensuremath{-}23.3}
\renewcommand{\kpDegHoldKinSkillThree}{10.4}
\renewcommand{\kpDegHoldKinSkillThreeHi}{12.4}
\renewcommand{\kpDegHoldKinSkillThreeLo}{8.2}
\renewcommand{\kpDevDirMaeDRel}{1.42}
\renewcommand{\kpDevDirMaeVEgo}{0.19}
\renewcommand{\kpDevDirMaeVRel}{0.43}
\renewcommand{\kpDevDirSkillFive}{19.6}
\renewcommand{\kpDevDirSkillOne}{\ensuremath{-}8.8}
\renewcommand{\kpDevDirSkillThree}{16.2}
\renewcommand{\kpDevFreeOpenSkillOne}{16.6}
\renewcommand{\kpDevFreeOpenSkillThree}{23.6}
\renewcommand{\kpDevFreeRnnSkillThree}{19.7}
\renewcommand{\kpDevGrafitiSkillThree}{1.4}
\renewcommand{\kpDevKinMaeDRel}{1.27}
\renewcommand{\kpDevKinMaeVEgo}{0.11}
\renewcommand{\kpDevKinMaeVRel}{0.44}
\renewcommand{\kpDevKinOpenSkillOne}{18.6}
\renewcommand{\kpDevKinOpenSkillThree}{20.4}
\renewcommand{\kpDevKinSkillFive}{25.0}
\renewcommand{\kpDevKinSkillOne}{22.8}
\renewcommand{\kpDevKinSkillThree}{26.0}
\renewcommand{\kpDevLeadKinSkillThree}{17.8}
\renewcommand{\kpFEightDiff}{+8.3}

\renewcommand{\kpFOneDiff}{+10.7}

\renewcommand{\kpFlopsDirectM}{8.9}
\renewcommand{\kpFlopsFreeOpenM}{10.7}
\renewcommand{\kpFlopsFreeRnnM}{10.7}
\renewcommand{\kpFlopsGrafitiM}{406.2}
\renewcommand{\kpFlopsKinM}{10.7}
\renewcommand{\kpFlopsKinOpenM}{10.7}
\renewcommand{\kpFreshHumKinSkillThree}{25.8}
\renewcommand{\kpFreshHumLeadKinSkillThree}{26.2}
\renewcommand{\kpFreshHumRetrainKinSkillThree}{26.3}
\renewcommand{\kpFreshHumRetrainLeadKinSkillThree}{26.5}
\renewcommand{\kpFreshKinSkillThree}{29.4}
\renewcommand{\kpFreshLeadKinSkillThree}{23.2}

\renewcommand{\kpGrafitiParams}{275.3}

\renewcommand{\kpHZThreeLevel}{24.9}

\renewcommand{\kpHumLeadKinSkillThree}{21.4}
\renewcommand{\kpHumRetrainKinSkillThree}{25.5}
\renewcommand{\kpHumRetrainLeadKinSkillThree}{21.9}

\renewcommand{\kpInteraction}{+9.5}

\renewcommand{\kpPThreeFlippedDiff}{+1.6}

\renewcommand{\kpPTwoDiffFour}{+1.2}
\renewcommand{\kpPTwoHiFour}{2.5}
\renewcommand{\kpPTwoLoFour}{0.03}
\renewcommand{\kpParamsDirect}{268.6}
\renewcommand{\kpParamsFree}{270.4}
\renewcommand{\kpParamsIdmResid}{271.1}
\renewcommand{\kpParamsKin}{270.2}
\renewcommand{\kpParamsKinOpen}{270.2}

\renewcommand{\kpQuarterDirSkillThree}{3.7}
\renewcommand{\kpQuarterKinSkillThree}{24.9}

\renewcommand{\nDeltaEqSkill}{2.0}
\renewcommand{\nDeltaEqSkill}{2}
\renewcommand{\nFOneNAnchors}{319.9k}
\renewcommand{\nFactRMainEval}{2.63M}
\renewcommand{\nHZOneNAnchors}{53.4k}
\renewcommand{\nHumFreshEvalAnchors}{37.8k}
\renewcommand{\nPOneNAnchors}{2.15M}

\newcolumntype{L}[1]{>{\hsize=#1\hsize\linewidth=\hsize\raggedright\arraybackslash}X}
\newcolumntype{R}[1]{>{\hsize=#1\hsize\linewidth=\hsize\raggedleft\arraybackslash}X}
\newcommand{\tablehead}{\rowcolor{palblue}}
\newcommand{\tablenote}[1]{\par\smallskip\begin{minipage}{\linewidth}\footnotesize #1\end{minipage}}
\newcommand{\ci}[3]{#1\,[#2,\allowbreak\,#3]}
\newcommand{\pairci}[1]{\csname #1Diff\endcsname\,[\csname #1Lo\endcsname,\allowbreak\,\csname #1Hi\endcsname]}
\newcommand{\ex}{\textsuperscript{\dag}}
\usepackage[hidelinks]{hyperref}
\hypersetup{pdfauthor={Jingxin Yang, Suyang Chen, Chuheng Wei, Yuechen Guo, Chaoyun Yang, Yuhang Wang},pdftitle={Forecasting Car-Following Dynamics from Naturalistic Driving Logs},pdfsubject={Car-following dynamics forecasting},pdfkeywords={Physics-informed AI, Car-following, Dynamics forecasting, Kinematic integration, Closed-loop state feedback, Asynchronous time series}}
\begin{document}
\title{Forecasting Car-Following Dynamics from Naturalistic Driving Logs}
\titlerunning{Forecasting Car-Following Dynamics}
\author{Jingxin Yang\inst{1} \and Suyang Chen\inst{2} \and Chuheng Wei\inst{3} \and\newline Yuechen Guo\inst{4} \and Chaoyun Yang\inst{5} \and Yuhang Wang\inst{4}\thanks{Corresponding author: \email{yuhangw@usf.edu}.}}
\authorrunning{J. Yang et al.}
\institute{\textsuperscript{1} Stanford University \quad
\textsuperscript{2} University of Florida \quad
\textsuperscript{3} Purdue University\\
\textsuperscript{4} University of South Florida \quad
\textsuperscript{5} Tongji University}
\maketitle
\begin{abstract}
Forecasting car-following dynamics, how a car's speed and following distance evolve over the next few seconds, requires capturing multi-rate onboard signals while respecting basic motion physics. Standard sequence models flatten ego, lead, and lane streams together and predict future states independently, leading to short-horizon jumps and physically inconsistent trajectories. We propose \emph{K-FB}, which encodes each stream separately, exchanges messages across recurrent cells to predict longitudinal forcing, advances the trajectory via exact kinematic equations, and feeds the predicted state back at every step. Scored at raw observation times before any intervention or disengagement, ablations separate two complementary gains: stream-grouped coupling already beats a capacity-matched monolithic GRU by \kpABFiveDiff\ skill points over 3\,s in open loop, while closed-loop state feedback turns open-loop integration drift (\kpABThreeDiff\ points) into a \kpABOneDiff-point gain over unconstrained feedback. Across \nFOneNDrivers\ unseen drivers, \emph{K-FB} gains \kpFOneDiff\ points over the direct GRU and \kpFEightDiff\ over unconstrained feedback, transfers zero-shot to manual following, and retains accuracy at only 25\% training scale.
\end{abstract}
\begin{figure}[!ht]
\centering
\includegraphics[width=\textwidth]{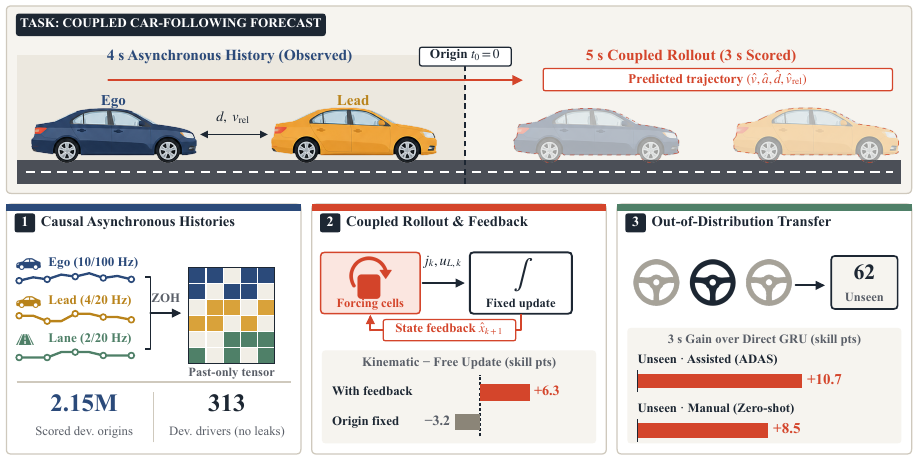}
\caption{Overview of car-following forecasting. Top: 4\,s asynchronous history and 5\,s rollout (3\,s scored; schematic). Bottom: (1) past-only causal histories, (2) message-coupled forcing with constrained kinematic integration and state feedback, and (3) 3\,s skill-point gains on unseen drivers.}
\label{fig:teaser}
\end{figure}
\section{Introduction}
Short-horizon car-following forecasting asks how ego motion and inter-vehicle spacing evolve over the next several seconds from past vehicle logs (Fig.~\ref{fig:teaser}). Unlike current-state filtering or motion planning, the target is the factual trajectory subsequently observed before a control transition. Naturalistic fleet logs pose three structural challenges beyond synchronous sequence regression: streams arrive asynchronously at heterogeneous rates (2--100\,Hz), lead tracks suffer intermittent dropouts, and driver interventions or assistance exits shift the control regime mid-horizon.

Addressing these properties requires both a multi-rate input representation and a physically consistent rollout mechanism. Monolithic decoders that ingest flattened histories and output unconstrained state increments exhibit discontinuities near the forecast origin and violate the differential identities linking jerk, acceleration, speed, and spacing. Conversely, classical laws such as GHR~\cite{gazis1961ghr} or IDM~\cite{treiber2000idm} ensure integrable trajectories but impose rigid stimulus--response formulas restricted to relative lead spacing.

We bridge this gap with a stream-grouped, message-coupled recurrent predictor paired with a constrained kinematic integrator and closed-loop state feedback. Modality-grouped encoders process ego, lead, lane, quality, and control-context streams on a past-only grid, conditioning three coupled GRU cells that exchange dense messages and emit longitudinal forcing. A $2\times2$ factorial study disentangles representation from rollout dynamics: stream-grouped coupled encoding alone yields large open-loop gains (\kpABFiveDiff\ skill points over a capacity-matched monolithic GRU), yet unconstrained increments degrade under closed-loop feedback (\kpABFourDiff\ points) and remain physically inconsistent. Pairing constrained kinematic integration with closed-loop state feedback eliminates open-loop drift (\kpABTwoDiff\ points over open-loop integration; \kpABOneDiff\ over unconstrained feedback), delivering both peak composite skill and integrable trajectories.

We contribute: \textbf{(1) Stream-grouped coupled forecasting}: a strictly causal, native-time predictor combining multi-rate stream encoders, age and missingness channels, and message-coupled forcing cells; \textbf{(2) Structure--feedback attribution}: a $2\times2$ factorial and horizon analysis showing why kinematic integration requires closed-loop state access to prevent multi-step drift while removing step-one jumps; and \textbf{(3) Generalization and hybrid validation}: driver-disjoint evaluations across \nPOneNDrivers\ development and \nFOneNDrivers\ unseen drivers, manual following, 25\% training data, stream dropouts, fitted GHR, and a capacity-matched IDM-plus-residual hybrid baseline.

\begin{figure}[t]
\centering
\includegraphics[width=\textwidth]{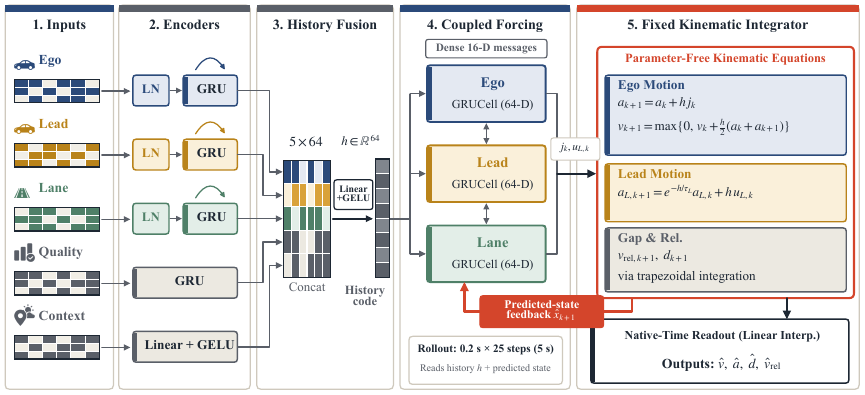}
\caption{Model architecture (\emph{K-FB}). Stream-grouped encoders fuse into a 64-D history code $h$ conditioning three message-coupled GRU cells that drive a constrained kinematic integrator (Eq.~\eqref{eq:update}) with closed-loop state feedback $\hat x_{k+1}$ (full channel and head specs in Sect.~\ref{sec:method} and Appendix~\ref{app:spec}).}
\label{fig:architecture}
\end{figure}

\section{Related Work}
\paragraph{Naturalistic takeover and longitudinal studies.}
ADAS-TO aligns forward video and vehicle logs to characterize takeover scenarios~\cite{adasto_dataset}, and subsequent work fits GHR laws to post-takeover trajectories to relate excess looming to disengagement~\cite{adasto_longitudinal}. Whereas those studies analyze post-takeover recovery or event cues, we formulate pre-transition control-continuation forecasting from asynchronous logs and isolate how kinematic integration interacts with state feedback.

\paragraph{Parametric and hybrid car-following dynamics.}
Classical laws such as GHR~\cite{gazis1961ghr} and IDM~\cite{treiber2000idm} prescribe acceleration from speed and spacing~\cite{kesting2008calibrating}, while physics-informed and residual models~\cite{mo2021physics,yin2021aphynity,salzmann2020trajectronpp} pair analytical laws or integrators with neural networks. We benchmark against both training-fold-fitted GHR and a capacity-matched IDM-plus-residual hybrid (\emph{IDM-Resid}), showing that history-conditioned forcing over exact kinematics outperforms prescribed response formulas.

\paragraph{Irregular and multi-rate time series.}
Irregular-sequence models include decay RNNs (GRU-D~\cite{che2018grud}), neural CDEs~\cite{kidger2020neuralcde}, and observation-graph or patch transformers such as GraFITi and t-PatchGNN~\cite{yalavarthi2024grafiti,zhang2024tpatchgnn}. Instead of flattening vehicle channels into a dense event graph with high compute cost, we align streams via causal zero-order hold with explicit age and missingness channels and score predictions at native timestamps.

\section{Task, Data, and Evaluation}
\label{sec:data}

\begin{table}[htbp]
\caption{Evaluation populations.}
\label{tab:data}
\centering\small
\setlength{\tabcolsep}{3pt}
\begin{tabularx}{\linewidth}{@{}L{1}R{1}R{1}R{1}R{1}R{1}@{}}
\toprule
\tablehead & \shortstack{Assisted\\eligible} & \shortstack{Assisted\\dev.} & \shortstack{Assisted\\unseen} & \shortstack{Manual\\dev.} & \shortstack{Manual\\unseen}\\
\midrule
Drivers & \nFactAnchorDonglesEval & \nPOneNDrivers & \nFOneNDrivers & \nHZOneNDrivers & \nHumFreshEvalDrivers\\
\rowcolor{palbluepale}
Origins & \nFactRMainEval & \nPOneNAnchors & \nFOneNAnchors & \nHZOneNAnchors & \nHumFreshEvalAnchors\\
\bottomrule
\end{tabularx}
\tablenote{Origins are rounded. Dev./unseen columns give 3\,s scored populations, except manual unseen (candidates). Manual dev. is zero-shot. Columns are not additive; both assisted unseen comparisons reuse one cohort.}
\end{table}

\paragraph{Data and populations.}
We combine ADAS-TO clips~\cite{adasto_dataset,adasto_longitudinal} with continuous routes from the same openpilot stack~\cite{openpilot} across internal and community fleets (one device per driver). The development pool spans \nFactDevDongles\ drivers across \nFactNativeRoutesDev\ continuous routes (\nFactRecordedHoursDev\ hours) and \nFactLegacyCoverClips\ clips (\nLegacySharePct\% of eligible assisted origins; driver identities overlap). Table~\ref{tab:data} lists all driver-disjoint cohorts.

\begin{figure}[htbp]
\centering
\includegraphics[width=\textwidth]{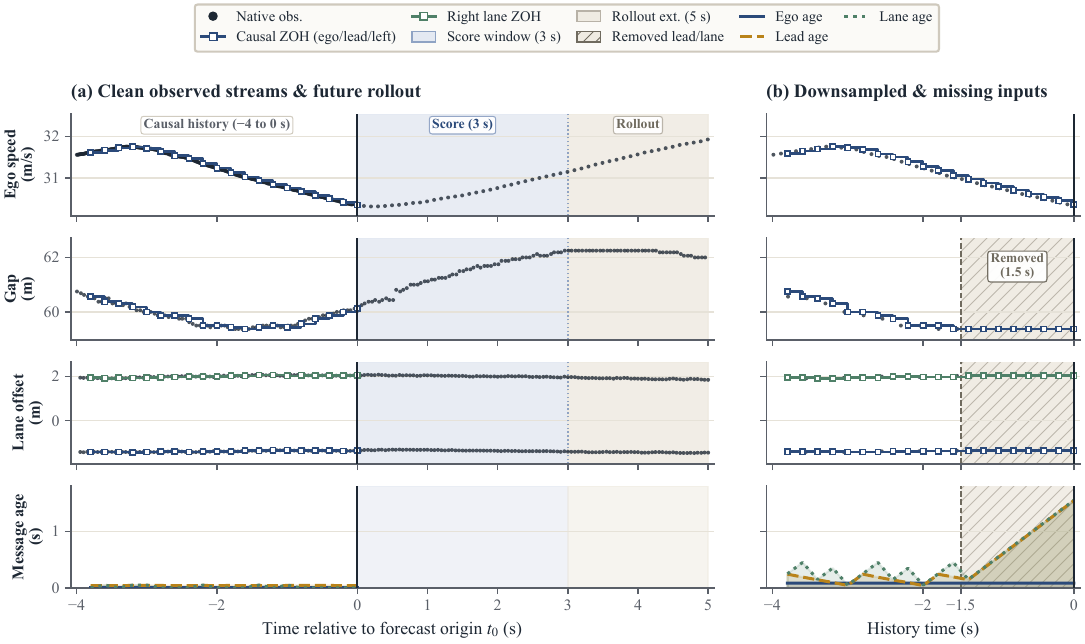}
\caption{Asynchronous inputs. (a) Native observations, causal ZOH values, message age, 3\,s window, and 5\,s rollout. (b) Downsampling and $[-1.5,0]$\,s lead/lane dropout, causing linear age growth.}
\label{fig:logging}
\end{figure}

\paragraph{Causal inputs and regime boundaries.}
At origin $t_0$, inputs span $[t_0-\nHistS\,\mathrm{s},t_0]$ on a $\nGridS\,\mathrm{s}$ grid (\nHistSteps\ steps). Fifteen raw signals across ego \texttt{carState}, two \texttt{radarState} lead tracks, and lane geometry each form \kpChannelsPerField\ channels: causal zero-order-hold (ZOH) value, message age, validity bit, and \nMtypeClasses-way missingness type (Fig.~\ref{fig:logging}a), joined by \nDerivedChannels\ derived lead features, \kpQualityCols\ quality columns, and a \kpCtxClasses-class control context over \nCtrlWindowS\,s (Appendix~\ref{app:spec}). Low-rate `qlog` (\nFactRMainQlogPct\%) samples ego, lead, and lane at 10, 4, and 2\,Hz; high-rate `rlog` uses 100, 20, and 20\,Hz. Driver inputs, identities, and post-$t_0$ messages are excluded.

Assisted origins require \nHistS\,s of continuous engagement, valid clocks, and core ego age $\le\nCoreGapS\,\mathrm{s}$. Rollouts span \nSteps\ steps (\kpRolloutS\,s), with primary error averaged over all legal native observations in $(t_0,t_0+\nHorizonMainS\,\mathrm{s}]$. To isolate active-regime dynamics before human takeover inputs, targets end at $b=\min(t_{\mathrm{input}}-\epsilon,t_{\mathrm{exit}})$ ($\epsilon=2T_{\mathrm{carState}}+\nEpsExtraS\,\mathrm{s}$) within the origin lead episode (\nFullThreeSPct\% span a full 3\,s window; \nNoLegalPct\% end before the first target). Predictions are linearly interpolated to native timestamps; observations are uninterpolated. Manual cohorts use continuous routes with assistance off, valid lead, speed $\ge\nHumMinSpeedMps\,\mathrm{m/s}$, and $\ge\nHumGapS\,\mathrm{s}$ since prior engagement.

\paragraph{Evaluation protocol.}
Development uses \nFolds\ driver-disjoint folds $\times$ \nSeeds\ seeds (15\% inner validation; \nFactPilotDongles\ pilot drivers). Transfer is tested on \nFOneNDrivers\ unseen assisted and \nHumFreshEvalDrivers\ unseen manual drivers. For field $f$ and horizon $H$, skill relative to origin hold is $S_f(H)=1-\mathrm{MAE}_f(H)/\mathrm{MAE}_{f,\mathrm{hold}}(H)$ in skill points ($100S$), averaged over $\{v,a,d,v_{\rm rel}\}$ (\nPOneNObs\ development observations) or $\{d,v_{\rm rel}\}$ against GHR. Paired \nCIlevel\% CIs use \nBootstrapB\ driver-clustered bootstraps~\cite{field2007clusterboot}; improvements require CIs excluding zero, extending past $\pm\nDeltaEqSkill$ points, and matching sign across seeds ($\dagger$: exploratory).

\section{Stream-Grouped Kinematic Forecasting}
\label{sec:method}
\paragraph{Coupled state and constrained integrator.}
Longitudinal state $(v,a,d,\allowbreak v_{\rm rel},\allowbreak a_L)$ obeys $\dot v=a$, $\dot d=v_{\rm rel}$, and $\dot v_{\rm rel}=a_L-a$ ($\hat v_{L,k}=\hat v_k+\hat v_{{\rm rel},k}$, lead acceleration state tracking \texttt{aLeadK}). At step $k$ ($\Delta t=\kpStepS\,\mathrm{s}$; denoted $h$ in Eq.~\eqref{eq:update}), forcing cells output ego jerk $j_k\in[-\kpJerkMax,\kpJerkMax]\,\mathrm{m/s^3}$ and lead forcing $u_{L,k}$ into the parameter-free constrained integrator $\mathcal{I}_h$:
\begin{equation}
\begin{aligned}
a_{k+1}&=a_k+h j_k,\qquad
v_{k+1}=\max\{0,\,v_k+\tfrac h2(a_k+a_{k+1})\},\\
a_{L,k+1}&=e^{-h/\tau_L}a_{L,k}+h u_{L,k},\\
v_{{\rm rel},k+1}&=v_{{\rm rel},k}+\tfrac h2(a_{L,k}+a_{L,k+1})-(v_{k+1}-v_k),\\
d_{k+1}&=d_k+\tfrac h2(v_{{\rm rel},k}+v_{{\rm rel},k+1}).
\end{aligned}\label{eq:update}
\end{equation}
A Linear--sigmoid head maps history code $h\in\mathbb{R}^{\kpWidth}$ to lead damping $\tau_L\in[\kpTauLeadMin,\kpTauLeadMax]$\,s. Physical bounds enforce $v_{k+1}\ge 0$, bounded jerk, constant-speed fallback ($a_{L,k}\equiv 0$) if origin $a_L$ is invalid, and lead freeze if $d\le\kpCollisionDistM$\,m. Six auxiliary lateral/lane states evolve in parallel within $x_k\in\mathbb{R}^{\kpStateDim}$ (Appendix~\ref{app:spec}).

\paragraph{Stream-grouped encoding and message-coupled rollout.}
Three stream encoders (Ego, Lead, Lane) apply LayerNorm and width-\kpWidth\ GRUs, joined by a width-\kpWidth\ quality GRU and Linear--GELU context layer; Linear--GELU fusion yields $h\in\mathbb{R}^{\kpWidth}$, initializing three rollout cells $s_{c,0}$ ($c\in\{\mathrm{ego},\mathrm{lead},\mathrm{lane}\}$). At step $k$, cells exchange synchronous \kpMsgDim-D linear messages $m_{c,k}=W_c s_{c,k}$:
\begin{equation}
\begin{aligned}
z_k&=\bigl[h,\,\tilde x_k,\,b_k,\,\phi(\hat x_k),\,b_{\phi,k},\,\hat p_k,\,\Delta t\bigr]\in\mathbb{R}^{\kpCellInputDim},\\
s_{c,k+1}&=\mathrm{GRUCell}_c\bigl([z_k,\,\textstyle\bigoplus_{c'\neq c} m_{c',k}],\,s_{c,k}\bigr),
\end{aligned}\label{eq:msg}
\end{equation}
concatenating standardized state $\tilde x_k\in\mathbb{R}^{\kpStateDim}$ and finite mask $b_k$, 8 interaction features $\phi(\hat x_k)$ and mask $b_{\phi,k}$, prior validity probabilities $\hat p_k\in[0,1]^3$, step $\Delta t$, and two incoming messages (total width \kpCellGruInputDim). Linear heads emit $(j_k,u_{L,k})$, lateral rates, and validity logits, mapped across \kpRolloutNodes\ nodes to 10 readout fields.

\paragraph{Factorial design and baselines.}\label{sec:baselines}
Holding the grouped encoder, coupled cells, and initialization fixed ($\approx\kpParamsKin$\,k params), we cross structure (\textbf{K}: $\mathcal{I}_h$ vs.\ \textbf{Free}: $\hat x_{k+1}=\hat x_k+\Delta t\,\mathrm{sd}\odot g_k$) with state access (\textbf{FB}: rolled-out $\hat x_k$ in $z_k$ vs.\ \textbf{Open}: origin $\hat x_0$ in $z_k$ with evolving hidden states/messages), forming \emph{K-FB}, \emph{K-Open}, \emph{Free-FB}, and \emph{Free-Open}. External baselines comprise: (i) monolithic \textbf{Direct GRU}~\cite{cho2014gru} (width \kpDirectWidth, \kpParamsDirect\,k params); (ii) \textbf{Fitted GHR}~\cite{gazis1961ghr} ($a_{\rm cmd}=\gamma v^m v_{\rm rel}/d^\ell$, global $\tau_L$, delay $\le\kpGhrDelayMaxS$\,s fitted on \kpGhrFitAnchors\ origins/fold inside the lagged $\tau_a=\kpTauA$\,s integrator); (iii) hybrid \textbf{IDM-Resid} (\kpParamsIdmResid\,k params), summing calibrated IDM acceleration with learned neural residual forcing inside $\mathcal{I}_h$~\cite{yin2021aphynity,mo2021physics}; and (iv) 2-layer \textbf{GraFITi}\ex~\cite{yalavarthi2024grafiti} (width \kpGrafitiWidth, \kpGrafitiHeads\ heads, \kpGrafitiParams\,k params; USHCN MSE \kpUshcnOurs). Models train up to \kpEpochsMax\ virtual epochs (\kpEpochAnchors\ origins, batch \kpBatch, patience \kpPatience) under standardized Huber ($\delta=\kpHuberDelta$), validity BCE (\kpValidityWeight), and forcing $L_2$ (\kpForcingPenalty\ in \emph{K}) losses using AdamW (decay $\kpWeightDecay$, cosine schedule, clip $\kpGradClip$; pilot-selected $\kpLrKin$ for kinematic/direct recurrent, $\kpLrFree$ for free/graph arms) and inner-validation checkpointing.

\section{Results}
\label{sec:results}

\begin{table}[htbp]
\caption{Forecast skill at 3\,s across cohorts and control modes.}
\label{tab:main}
\centering\small
\setlength{\tabcolsep}{2.5pt}
\begin{tabularx}{\linewidth}{@{}L{.92}L{.78}R{1.10}R{1.12}R{1.08}@{}}
\toprule
\tablehead Setting & Ours C/L & $\Delta$ GRU (C) & $\Delta$ Free-FB (C) & $\Delta$ GHR (L)\\
\midrule
A-Dev & \cellcolor{palgreen}\kpDevKinSkillThree/\kpDevLeadKinSkillThree & \pairci{kpPOne} & \pairci{kpABOne} & \ci{\kpPTwoDiffFour}{\kpPTwoLoFour}{\kpPTwoHiFour}\\
A-New & \cellcolor{palgreen}\kpFreshKinSkillThree/\kpFreshLeadKinSkillThree & \pairci{kpFOne} & \pairci{kpFEight} & \pairci{kpFTwo}\\
M-Dev / ZS & \cellcolor{palgreen}\kpHZThreeLevel/\kpHumLeadKinSkillThree & \pairci{kpHZOne} & \pairci{kpHZFive} & \pairci{kpHZTwo}\\
M-Dev / RT & \cellcolor{palgreen}\kpHumRetrainKinSkillThree/\kpHumRetrainLeadKinSkillThree & \pairci{kpHROne} & -- & \pairci{kpHRTwo}\\
M-New / ZS & \cellcolor{palgreen}\kpFreshHumKinSkillThree/\kpFreshHumLeadKinSkillThree & \pairci{kpHFOne} & -- & \pairci{kpHFTwo}\\
M-New / RT & \cellcolor{palgreen}\kpFreshHumRetrainKinSkillThree/\kpFreshHumRetrainLeadKinSkillThree & \pairci{kpHFThree} & -- & \pairci{kpHFFour}\\
\bottomrule
\end{tabularx}
\tablenote{Skill points ($100S$); paired 95\% driver-bootstrap CIs. C: $\{v,a,d,v_{\rm rel}\}$ composite; L: $\{d,v_{\rm rel}\}$ lead composite. A/M: assisted/manual; Dev/New: development/unseen drivers; ZS/RT: zero-shot/retrained. GRU: monolithic Direct GRU; Free-FB: unconstrained feedback; GHR: refitted for RT.}
\end{table}

\subsection{Architectural Decomposition, Feedback Crossover, and Baselines}
\begin{figure}[htbp]
\centering
\includegraphics[width=0.9\textwidth]{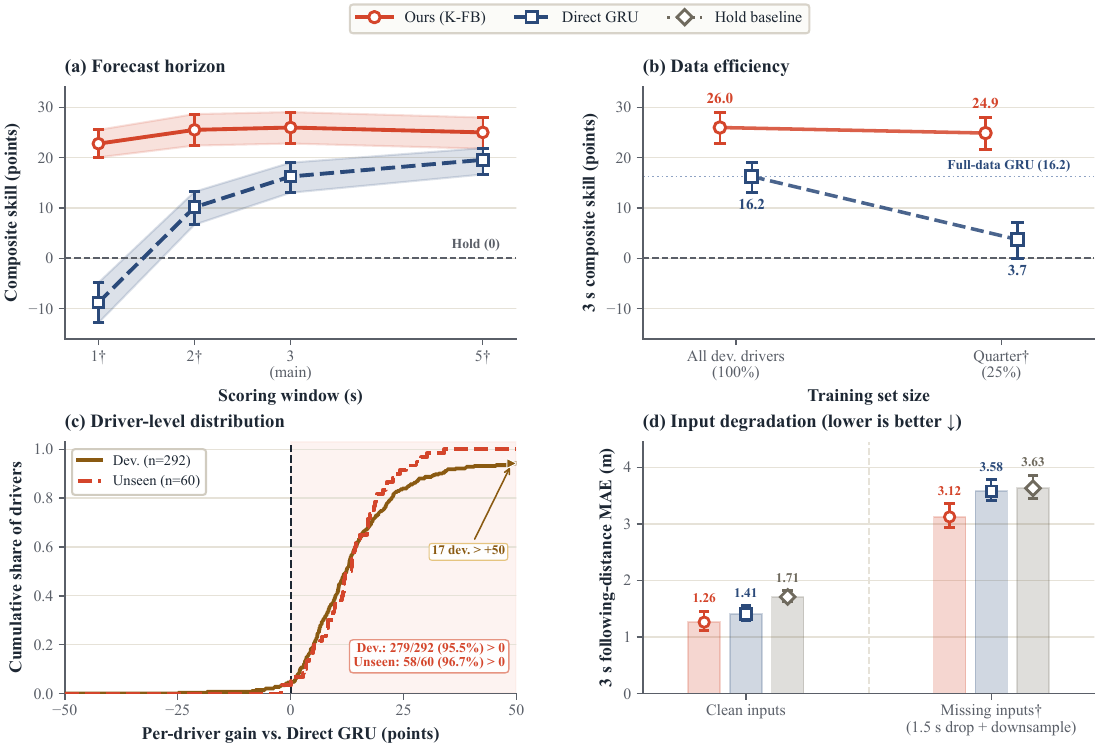}
\caption{Horizons, data scale, driver gains, and stream dropout. (a) Skill vs.\ window. (b) 100\% vs.\ 25\% training drivers. (c) Per-driver 3\,s gains over Direct GRU ($>$ marks 17 dev.\ drivers $>+50$). (d) Distance MAE under 1.5\,s lead/lane dropout and downsampling. Bars: 95\% bootstraps; $\dagger$: exploratory.}
\label{fig:evidence}
\end{figure}

Relative to the capacity-matched monolithic Direct GRU, \emph{K-FB} improves 3\,s composite skill by \pairci{kpPOne}\ points in development (Table~\ref{tab:main}; costs in Table~\ref{tab:cost}), cutting ego-speed MAE by 40\% (\kpDevDirMaeVEgo\ to \kpDevKinMaeVEgo\,m/s) and distance MAE from \kpDevDirMaeDRel\ to \kpDevKinMaeDRel\,m, while instantaneous derivatives remain similar ($a$: \kpDevKinMaeAEgo\ vs.\ \kpDevDirMaeAEgo\,m/s$^2$; $v_{\rm rel}$: \kpDevKinMaeVRel\ vs.\ \kpDevDirMaeVRel\,m/s). Across horizons (Fig.~\ref{fig:evidence}a), monolithic decoding suffers sharp 1\,s discontinuity (\kpDevDirSkillOne\ points, below constant hold), whereas \emph{K-FB} preserves origin continuity (\kpDevKinSkillOne\ points; gain \pairci{kpXSeventeen}\ex) and maintains its lead through 5\,s (\kpDevKinSkillFive\ vs.\ \kpDevDirSkillFive).

\begin{figure}[htbp]
\centering
\includegraphics[width=\textwidth]{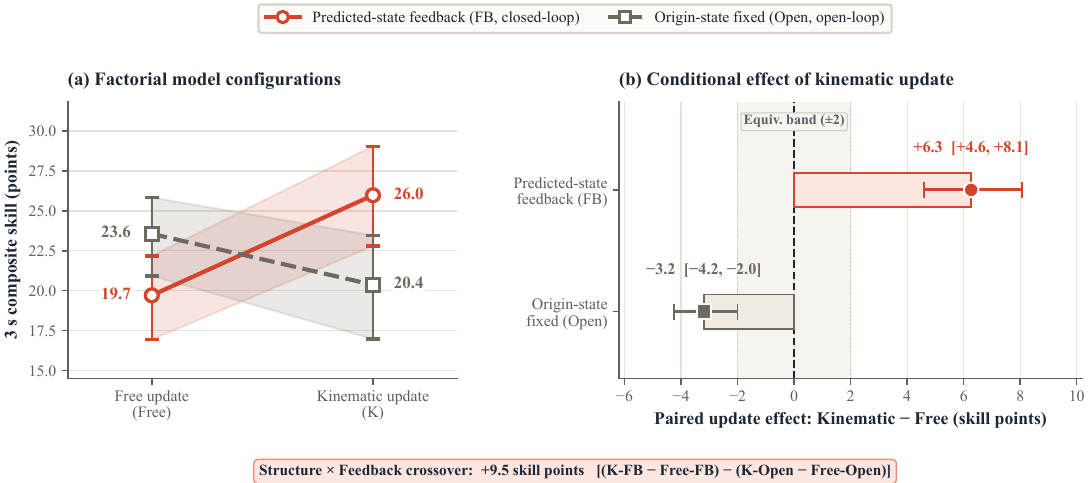}
\caption{Structure $\times$ feedback analysis. (a) 3\,s composite skill across shared-backbone models (95\% driver-bootstrap bands). (b) Paired kinematic-update effects under closed-loop (\emph{FB}) vs.\ open-loop (\emph{Open}) inputs ($\pm\nDeltaEqSkill$-point equivalence band shaded).}
\label{fig:interaction}
\end{figure}

The $2\times2$ factorial decomposition separates representation gains from rollout dynamics (Fig.~\ref{fig:interaction}). First, our stream-grouped, message-coupled backbone alone lifts 3\,s open-loop skill from \kpDevDirSkillThree\ to \kpDevFreeOpenSkillThree\ points (\emph{Free-Open}; gain \pairci{kpABFive}\ over Direct GRU), confirming the value of modality-grouped encoding on asynchronous logs. Yet \emph{Free-Open} emits kinematically inconsistent increments, and closing the loop around unconstrained increments induces autoregressive drift (\emph{Free-FB} drops \pairci{kpABFour}\ points to \kpDevFreeRnnSkillThree).

\begin{table}[htbp]
\caption{Model capacity, forward compute per origin, and 3\,s development skill.}
\label{tab:cost}
\centering\small
\setlength{\tabcolsep}{3pt}
\begin{tabularx}{\linewidth}{@{}L{1.18}R{.9}R{1.03}R{1.03}R{1.18}R{.72}R{.96}@{}}
\toprule
\tablehead & K-FB & K-Open & Free-FB & Free-Open & GRU & GraFITi\ex\\
\midrule
Params (k) & \cellcolor{palgreen}\kpParamsKin & \kpParamsKinOpen & \kpParamsFree & \kpParamsFree & \kpParamsDirect & \kpGrafitiParams\\
MFLOPs & \cellcolor{palgreen}\kpFlopsKinM & \kpFlopsKinOpenM & \kpFlopsFreeRnnM & \kpFlopsFreeOpenM & \kpFlopsDirectM & \kpFlopsGrafitiM\\
Skill (3\,s) & \cellcolor{palgreen}\kpDevKinSkillThree & \kpDevKinOpenSkillThree & \kpDevFreeRnnSkillThree & \kpDevFreeOpenSkillThree & \kpDevDirSkillThree & \kpDevGrafitiSkillThree\\
\bottomrule
\end{tabularx}
\tablenote{K/Free: constrained kinematic vs.\ unconstrained increment update; FB/Open: closed-loop predicted-state vs.\ origin-fixed input; GRU: monolithic Direct GRU. Hybrid \emph{IDM-Resid} uses \kpParamsIdmResid\,k parameters (\emph{K-FB} gain: \pairci{kpPThreeFlipped}\ points).}
\end{table}

Constrained kinematic integration resolves this trade-off when paired with feedback. At 1\,s, $\mathcal{I}_h$ helps even in open loop (\emph{K-Open} vs.\ \emph{Free-Open}: \pairci{kpXFiftyTwo}\ex, \kpDevKinOpenSkillOne\ vs.\ \kpDevFreeOpenSkillOne) by enforcing initial smoothness. By 3\,s, open-loop forcing without state visibility drifts (\emph{K-Open}: \kpDevKinOpenSkillThree, \pairci{kpABThree}\ vs.\ \emph{Free-Open}), whereas closed-loop feedback enables continuous self-correction (\emph{K-FB}: \kpDevKinSkillThree), beating \emph{K-Open} by \pairci{kpABTwo}\ and \emph{Free-FB} by \pairci{kpABOne}\ points (\kpInteraction-point crossover). Crucially, \emph{K-FB} also outperforms the hybrid \textbf{IDM-Resid} baseline (\kpParamsIdmResid\,k params) by \pairci{kpPThreeFlipped}\ points across all folds and seeds, and exceeds observation-graph GraFITi\ex\ (\kpFlopsGrafitiM\ vs.\ \kpFlopsKinM\,MFLOPs) by \pairci{kpGOne}\ in development and \pairci{kpFNine}\ on unseen drivers.

\subsection{Sample Efficiency, Unseen Drivers, and Cross-Mode Transfer}
Kinematic structure confers strong sample efficiency (Fig.~\ref{fig:evidence}b): training on 25\% of development drivers changes \emph{K-FB} by just \pairci{kpXSix}\ex\ points (to \kpQuarterKinSkillThree\ex, within the $\pm\nDeltaEqSkill$-point equivalence band), whereas the Direct GRU drops \pairci{kpXEight}\ex\ points to \kpQuarterDirSkillThree\ex---leaving quarter-data \emph{K-FB} \pairci{kpXThirtyOne}\ex\ points above the full-data Direct GRU.

Across \nFOneNDrivers\ unseen assisted drivers, \emph{K-FB} gains \pairci{kpFOne}\ points over Direct GRU and \pairci{kpFEight}\ over \emph{Free-FB}, improving \kpFOneDriversPos/\kpFOneDriversValid\ scored drivers (\kpPOneDriversPos/\kpPOneDriversValid\ in development; Fig.~\ref{fig:evidence}c). Gains transfer zero-shot and after retraining to manual following (Table~\ref{tab:main}). On lead metrics $\{d,v_{\rm rel}\}$, \emph{K-FB} beats calibrated GHR on unseen assisted drivers (\pairci{kpFTwo}) and assisted development (\ci{\kpPTwoDiffFour}{\kpPTwoLoFour}{\kpPTwoHiFour}; equal-driver weighting in Appendix~\ref{app:weighting}), while matching GHR across all manual cohorts without assuming a parametric response law---and jointly predicting ego $(v,a)$.

\begin{figure}[htbp]
\centering
\includegraphics[width=\textwidth]{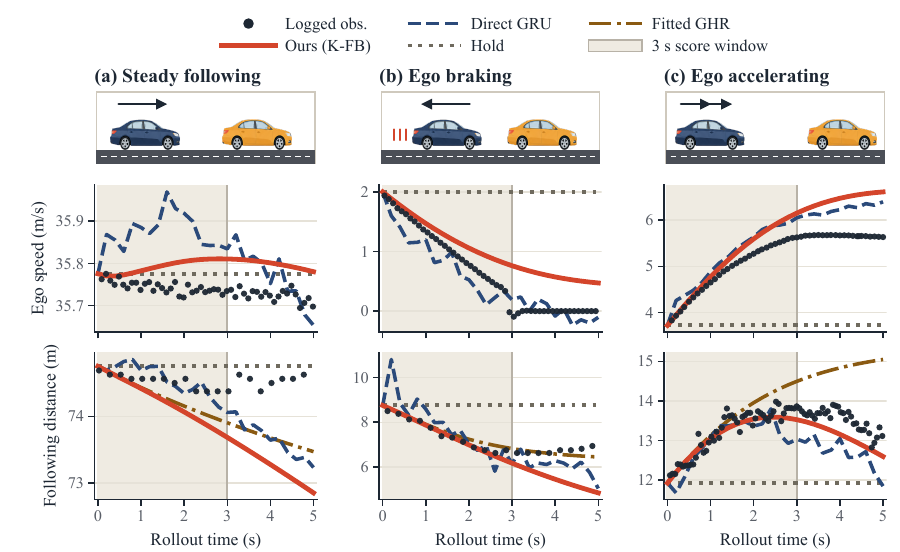}
\caption{Source-selected rollouts: (a) steady following, (b) ego braking, and (c) ego accelerating. Top: regime schematics. Middle/bottom: native observations and 5\,s ego-speed and distance rollouts (3\,s window shaded).}
\label{fig:cases}
\end{figure}

\subsection{Asynchronous Stream Dropout and Qualitative Regimes}
Under `rlog` downsampling and $[-1.5,0]$\,s lead/lane dropout (Fig.~\ref{fig:logging}b), normalizing by the matched-information degraded-hold reference isolates predictive value beyond holding the last pre-dropout state: \emph{K-FB} achieves \ci{\kpDegHoldKinSkillThree}{\kpDegHoldKinSkillThreeLo}{\kpDegHoldKinSkillThreeHi}\ex\ points, beating \emph{Free-FB} by \pairci{kpXFiftySeven}\ex\ and Direct GRU (\kpDegHoldDirSkillThree\ex). Against clean hold, missing 1.5\,s of lead motion raises distance MAE across models (Fig.~\ref{fig:evidence}d), yet \emph{K-FB} loses \pairci{kpQOne}\ fewer points than Direct GRU (dropout augmentation is equivalent at \pairci{kpQSix}).

In Fig.~\ref{fig:cases}, Direct GRU exhibits jagged step-one jumps ($>2$\,m at $t=0.2$\,s in Fig.~\ref{fig:cases}b), whereas \emph{K-FB} yields smooth, integrable trajectories that track gap curvature under acceleration (Fig.~\ref{fig:cases}c). Remaining boundary effects include gradual multi-second gap drift in steady cruising (Fig.~\ref{fig:cases}a) and a small positive speed tail after full stops (Fig.~\ref{fig:cases}b), as continuous clamping $\max(0,v)$ omits a discrete standstill latch.

\FloatBarrier

\section{Discussion and Scope}
Our study clarifies how multi-rate representation and physical structure complement each other. Separating asynchronous streams with explicit age/missingness channels and cross-stream message passing drives a large open-loop gain over monolithic RNNs (\emph{Free-Open}), yet unconstrained increments violate differential kinematics and destabilize under closed-loop rollout (\emph{Free-FB}). Coupling a constrained kinematic integrator with closed-loop state feedback (\emph{K-FB}) achieves peak skill, stabilizes autoregression, preserves accuracy at 25\% training scale, and guarantees calculus-consistent $(v,a,d,v_{\rm rel})$ trajectories---surpassing both fitted GHR on unseen assisted drivers and hybrid \emph{IDM-Resid} without assuming a fixed stimulus--response formula.

Regarding scope, pre-transition target truncation intentionally evaluates active-regime continuation rather than counterfactual post-takeover control; adding a discrete standstill latch or hazard-entry head is a natural next step for stop-and-go monitoring. Finer sub-ablations decoupling jerk bounds from lead damping and evaluations across multi-vendor sensor suites will further broaden applicability.

\section{Conclusion}
We introduced \emph{K-FB}, pairing stream-grouped, message-coupled recurrent forcing with a constrained kinematic integrator and closed-loop state feedback for asynchronous driving logs. Across \nPOneNDrivers\ development and \nFOneNDrivers\ unseen drivers, grouped coupled encoding provides strong open-loop representations, while closed-loop feedback converts kinematic integration from an open-loop drift liability (\kpABThreeDiff\ points) into a consistent advantage (\kpABOneDiff\ over unconstrained feedback; \kpPThreeFlippedDiff\ over hybrid \emph{IDM-Resid}), transferring across unseen drivers, manual following, and 25\% data regimes.

\bibliographystyle{splncs04}
\bibliography{references}

@inproceedings{salzmann2020trajectronpp,
  author        = {Salzmann, Tim and Ivanovic, Boris and Chakravarty, Punarjay and Pavone, Marco},
  title         = {{Trajectron++}: Dynamically-Feasible Trajectory Forecasting with Heterogeneous Data},
  booktitle     = {Computer Vision -- ECCV 2020},
  series        = {Lecture Notes in Computer Science},
  pages         = {683--700},
  publisher     = {Springer International Publishing},
  address       = {Cham},
  year          = {2020},
  doi           = {10.1007/978-3-030-58523-5_40},
  eprint        = {2001.03093},
  archivePrefix = {arXiv},
  primaryClass  = {cs.RO}
}

@inproceedings{yin2021aphynity,
  author    = {Yin, Yuan and Le Guen, Vincent and Dona, J{\'e}r{\'e}mie and de B{\'e}zenac, Emmanuel and Ayed, Ibrahim and Thome, Nicolas and Gallinari, Patrick},
  title     = {Augmenting Physical Models with Deep Networks for Complex Dynamics Forecasting},
  booktitle = {International Conference on Learning Representations (ICLR)},
  year      = {2021},
  url       = {https://openreview.net/forum?id=kmG8vRXTFv}
}

@article{yalavarthi2024grafiti,
  author  = {Yalavarthi, Vijaya Krishna and Madhusudhanan, Kiran and Scholz, Randolf and Ahmed, Nourhan and Burchert, Johannes and Jawed, Shayan and Born, Stefan and Schmidt-Thieme, Lars},
  title   = {{GraFITi}: Graphs for Forecasting Irregularly Sampled Time Series},
  journal = {Proceedings of the AAAI Conference on Artificial Intelligence},
  volume  = {38},
  number  = {15},
  pages   = {16255--16263},
  year    = {2024},
  month   = mar,
  doi     = {10.1609/aaai.v38i15.29560}
}

@inproceedings{zhang2024tpatchgnn,
  author    = {Zhang, Weijia and Yin, Chenlong and Liu, Hao and Zhou, Xiaofang and Xiong, Hui},
  title     = {Irregular Multivariate Time Series Forecasting: A Transformable Patching Graph Neural Networks Approach},
  booktitle = {Proceedings of the 41st International Conference on Machine Learning},
  series    = {Proceedings of Machine Learning Research},
  volume    = {235},
  pages     = {60179--60196},
  publisher = {PMLR},
  year      = {2024},
  month     = jul,
  url       = {https://proceedings.mlr.press/v235/zhang24bw.html}
}

@inproceedings{kidger2020neuralcde,
  author    = {Kidger, Patrick and Morrill, James and Foster, James and Lyons, Terry},
  title     = {Neural Controlled Differential Equations for Irregular Time Series},
  booktitle = {Advances in Neural Information Processing Systems 33 (NeurIPS 2020)},
  pages     = {6696--6707},
  publisher = {Curran Associates, Inc.},
  year      = {2020},
  url       = {https://proceedings.neurips.cc/paper/2020/hash/4a5876b450b45371f6cfe5047ac8cd45-Abstract.html}
}

@article{che2018grud,
  author  = {Che, Zhengping and Purushotham, Sanjay and Cho, Kyunghyun and Sontag, David and Liu, Yan},
  title   = {Recurrent Neural Networks for Multivariate Time Series with Missing Values},
  journal = {Scientific Reports},
  volume  = {8},
  pages   = {6085},
  year    = {2018},
  month   = apr,
  doi     = {10.1038/s41598-018-24271-9}
}

@article{adasto_dataset,
  author        = {Wang, Yuhang and Xu, Yiyao and Sun, Jingran and Zhou, Hao},
  title         = {{ADAS-TO}: A Large-Scale Multimodal Naturalistic Dataset and Empirical Characterization of Human Takeovers during {ADAS} Engagement},
  journal       = {arXiv preprint arXiv:2603.06986},
  year          = {2026},
  month         = mar,
  eprint        = {2603.06986},
  archivePrefix = {arXiv},
  primaryClass  = {cs.HC},
  url           = {https://arxiv.org/abs/2603.06986}
}

@misc{openpilot,
  author       = {{comma.ai}},
  title        = {openpilot: An Operating System for Robotics},
  howpublished = {Software, \url{https://github.com/commaai/openpilot}},
  year         = {2026}
}

@article{adasto_longitudinal,
  author        = {Wang, Yuhang and Zhou, Hao},
  title         = {Driver Takeovers and Longitudinal Responses Analysis from Naturalistic Driving},
  journal       = {arXiv preprint arXiv:2611.08798},
  year          = {2026},
  month         = nov,
  eprint        = {2611.08798},
  archivePrefix = {arXiv},
  primaryClass  = {cs.HC},
  url           = {https://arxiv.org/abs/2611.08798}
}

@article{field2007clusterboot,
  author  = {Field, C. A. and Welsh, A. H.},
  title   = {Bootstrapping Clustered Data},
  journal = {Journal of the Royal Statistical Society Series B: Statistical Methodology},
  volume  = {69},
  number  = {3},
  pages   = {369--390},
  year    = {2007},
  doi     = {10.1111/j.1467-9868.2007.00593.x}
}

@article{treiber2000idm,
  author  = {Treiber, Martin and Hennecke, Ansgar and Helbing, Dirk},
  title   = {Congested Traffic States in Empirical Observations and Microscopic Simulations},
  journal = {Physical Review E},
  volume  = {62},
  number  = {2},
  pages   = {1805--1824},
  year    = {2000},
  doi     = {10.1103/PhysRevE.62.1805}
}

@article{gazis1961ghr,
  author  = {Gazis, Denos C. and Herman, Robert and Rothery, Richard W.},
  title   = {Nonlinear Follow-the-Leader Models of Traffic Flow},
  journal = {Operations Research},
  volume  = {9},
  number  = {4},
  pages   = {545--567},
  year    = {1961},
  doi     = {10.1287/opre.9.4.545}
}

@article{kesting2008calibrating,
  author  = {Kesting, Arne and Treiber, Martin},
  title   = {Calibrating Car-Following Models by Using Trajectory Data: Methodological Study},
  journal = {Transportation Research Record: Journal of the Transportation Research Board},
  volume  = {2088},
  number  = {1},
  pages   = {148--156},
  year    = {2008},
  doi     = {10.3141/2088-16}
}

@inproceedings{cho2014gru,
  author = {Cho, Kyunghyun and van Merri{\"e}nboer, Bart and Gulcehre, Caglar and Bahdanau, Dzmitry and Bougares, Fethi and Schwenk, Holger and Bengio, Yoshua},
  title = {Learning Phrase Representations using {RNN} Encoder--Decoder for Statistical Machine Translation},
  booktitle = {Proceedings of the 2014 Conference on Empirical Methods in Natural Language Processing (EMNLP)},
  pages = {1724--1734},
  doi = {10.3115/v1/D14-1179},
  year = {2014}
}

@article{mo2021physics,
 author={Mo, Zhaobin and Shi, Rongye and Di, Xuan},
 title={A physics-informed deep learning paradigm for car-following models},
 journal={Transportation Research Part C: Emerging Technologies},
 volume={130}, pages={103240}, year={2021}, doi={10.1016/j.trc.2021.103240}
}
\appendix

\renewcommand{\theHsection}{appendix.\Alph{section}}

\section{Technical Specifications and Sensitivity}

\begin{table}[htbp]
\caption{Equal-driver weighted skill contrasts at 3\,s.}
\label{tab:identity}
\centering\small
\setlength{\tabcolsep}{3pt}
\begin{tabularx}{\linewidth}{@{}L{.94}R{1.06}@{\hspace{10pt}}L{.94}R{1.06}@{}}
\toprule
\tablehead Contrast & $\Delta$ [95\% CI] & Contrast & $\Delta$ [95\% CI]\\
\midrule
A-Dev / GRU & \pairci{kpIdPOne} & M-Dev / GHR & \pairci{kpIdHZTwo}\\
\rowcolor{palbluepale}
A-Dev / GHR & \pairci{kpIdPTwo} & Change / GRU & \pairci{kpIdQOne}\\
A-New / GRU & \pairci{kpIdFOne} & Change / Aug. & \pairci{kpIdQFive}\\
\rowcolor{palbluepale}
A-New / GHR & \pairci{kpIdFTwo} & Degraded / Aug. & \pairci{kpIdQSix}\\
M-Dev / GRU & \pairci{kpIdHZOne} & & \\
\bottomrule
\end{tabularx}
\tablenote{Skill points ($100S$); \emph{K-FB} minus baseline. GHR uses $\{d,v_{\rm rel}\}$; manual rows are zero-shot. Change: degraded minus clean skill; Aug.: dropout-augmented \emph{K-FB}.}
\end{table}

\subsection{Input Channels, State Vector, and Objective}\label{app:spec}
On the $\nHistSteps$-step grid ($[-4,0]$\,s), \nRawFields\ raw signals cover ego \texttt{carState} (speed, acceleration, yaw/steering kinematics), primary/secondary \texttt{radarState} leads ($d,v_{\rm rel},a_L$, lateral offset), and left/right lane lines (valid at probability $\ge\kpLaneProbMin$). Each signal forms \kpChannelsPerField\ channels ($15\times 8=120$): ZOH value, age, validity bit, and \nMtypeClasses-way missingness (observed, hold, pre-track, dropout, invalid), joined by \nDerivedChannels\ derived lead features, \kpQualityCols\ quality columns (4 per group + 3 global), and a \kpCtxClasses-class control context over \nCtrlWindowS\,s. The \kpStateDim-D state $x_k$ combines $(v,a,d,v_{\rm rel},a_L)$ with 6 auxiliary lateral/lane states, mapped to 10 native-time readout fields. Training minimizes standardized Huber loss ($\delta=\kpHuberDelta$) over legal observations plus masked validity BCE (weight \kpValidityWeight) and forcing penalty $\kpForcingPenalty\,\mathbb{E}[(j_k/\kpJerkMax)^2+u_{L,k}^2]$ in \emph{K}. Benchmark splits and evaluation code on public ADAS-TO clips support reproducibility.

\subsection{Equal-Driver Weighting Sensitivity}\label{app:weighting}
Table~\ref{tab:identity} weights each driver equally rather than by origin count, confirming consistent gains over Direct GRU, unseen assisted GHR, and dropout baselines.

\end{document}